\documentclass[11pt]{article}
\usepackage[margin=2.3cm]{geometry}
\usepackage{amsmath,amssymb}
\usepackage{booktabs}
\usepackage{graphicx}
\usepackage{xcolor}
\usepackage{hyperref}
\usepackage{xurl}
\usepackage{enumitem}
\usepackage{placeins}
\usepackage{array}
\usepackage{fancyvrb}
\usepackage{tikz}
\usetikzlibrary{arrows.meta,positioning,calc,fit}
\setlist{nosep}
\hypersetup{colorlinks=true,linkcolor=blue!50!black,urlcolor=blue!50!black,citecolor=blue!50!black}

\newcounter{alg}
\renewcommand{\thealg}{\arabic{alg}}
\newcommand{\nClose}{16}
\newcommand{\medMin}{0.80}
\newcommand{\medMax}{1.00}
\newcommand{\ceilMin}{0.86}
\newcommand{\ceilMax}{1.00}
\newcommand{\ratioMin}{16,521}
\newcommand{\ratioMax}{65,132}
\newcommand{\oursStepsMin}{3.0\,k}
\newcommand{\oursStepsMax}{37.5\,k}
\newcommand{\rlStepsMin}{88\,M}
\newcommand{\rlStepsMax}{610\,M}
\newcommand{\nnMax}{0.02}
\newcommand{\nRuns}{18}
\newcommand{\nTasks}{6}
\newcommand{\oodTrainNN}{5}
\newcommand{\oodTasks}{6}
\newcommand{\oodWins}{11}
\newcommand{\oodTotal}{12}

\newcommand{\growOursMed}{1.2}

\newcommand{\growNNMed}{7.3}
\newcommand{\growNNMax}{46}
\newcommand{\trWins}{19}
\newcommand{\trTotal}{20}
\newcommand{\trMed}{11}
\newcommand{\speedGoMin}{6}
\newcommand{\speedGoMax}{22}
\newcommand{\speedPandaMin}{67}
\newcommand{\speedPandaMax}{321}
\newcommand{\moreHsBefore}{0.00}
\newcommand{\moreHsAfter}{1.00}
\newcommand{\moreCtrBefore}{0.49}
\newcommand{\moreCtrAfter}{0.75}

\newcommand{\thMassFit}{14.8}
\newcommand{\thMassTrue}{15.2}
\newcommand{\thDampFirst}{0.30}
\newcommand{\thDampFit}{1.85}
\newcommand{\thDampTrue}{2.00}
\newcommand{\thKdErr}{+158\%}
\newcommand{\thMuErr}{-37\%}
\newcommand{\thKneeErr}{-23\%}
\newcommand{\thKpFirst}{50.0}
\newcommand{\thKpTrue}{50.0}

\newcommand{\machHMin}{2.4}
\newcommand{\machHMax}{6.1}
\newcommand{\llmHMin}{0.3}
\newcommand{\llmHMax}{0.9}
\newcommand{\llmOutMin}{147}
\newcommand{\llmOutMax}{245}

\newcommand{\thMin}{19}
\newcommand{\thMax}{57}
\newcommand{\locMin}{290}
\newcommand{\locMax}{517}

\title{Equations, Not Networks:\\
LLM-Written Robot Models for Data-Efficient Control from One Video}
\author{Maxim Mednikov, Oren Gal}
\date{}

\begin{document}
\maketitle

\begin{abstract}
Robot controllers are typically trained either in a high-fidelity physics simulator or through extensive online interaction with the physical system. We investigate a third approach in which a large language model (LLM) observes a short demonstration video and writes a compact, differentiable physical model of the robot as equations in code. The model's physical constants are identified from a few short trajectories on the target robot, after which standard controllers (reinforcement learning or sampling-based planning) are trained or run inside the resulting surrogate. Reusing initial equations and recordings from earlier tasks, the same framework also supports behavior extrapolation from a single-sentence description without a video. To isolate the effect of the dynamics model, every other component (reference trajectory, reward or planner, hyperparameters, and evaluation) is frozen per task and shared across all methods. Across \nTasks{} locomotion and manipulation tasks on a simulated Unitree Go2 quadruped and a Franka Panda arm, controllers using the LLM-written models achieve median scores of \medMin{}--\medMax{}, compared to \ceilMin{}--\ceilMax{} for the same controllers trained in the true physics simulator. They require \oursStepsMin{}--\oursStepsMax{} environment steps on the target robot, whereas model-free reinforcement learning in true physics requires \rlStepsMin{}--\rlStepsMax{} steps to match those scores (\ratioMin{} to \ratioMax{} times fewer steps). As an ablation, a neural-network dynamics ensemble fitted to the exact same recordings and paired with the same controllers scores at most \nnMax{}. Although the neural network fits the recorded data more closely, its out-of-distribution (OOD) prediction error grows sharply on states visited during closed-loop execution, while the equation-based model degrades little.
\end{abstract}

\section{Introduction}
Obtaining a controller for a new robot behavior usually follows one of two paths. The first is to construct an accurate simulator and train inside it, which requires CAD geometry, inertial properties, actuator parameters, and engineering effort to assemble and tune. The second is to learn directly from interaction on the robot, which requires millions of environment steps and careful systems engineering to run safely on hardware~\cite{as2026whatmatters}. Control engineers often rely on a third option: they write down a simplified analytical model of the system and identify its few physical parameters from limited experimental data~\cite{ljung1999}. Such grey-box models are approximate, yet they extrapolate outside the training trajectories, evaluate quickly, and expose interpretable parameters that can be inspected and bounded. Writing the underlying equations, however, still requires domain expertise.

\begin{figure}[t]
\centering
\begin{tikzpicture}[scale=0.88, transform shape,
  box/.style={draw=black!75, rounded corners=3pt, align=center, minimum height=1.18cm, text width=2.95cm, font=\small},
  llm/.style={box, fill=orange!15},
  opt/.style={box, fill=blue!10},
  fix/.style={box, fill=gray!12},
  exe/.style={box, fill=green!12},
  arr/.style={-{Stealth[length=2.2mm]}, thick, draw=black!80},
  lab/.style={font=\scriptsize, align=center, text=black!80},
  swatch/.style={draw=black!60, rounded corners=1.5pt, minimum width=0.34cm, minimum height=0.22cm, inner sep=0pt},
  node distance=0.52cm and 0.48cm]
  \node[fix] (vid) {Video or sentence\\$\rightarrow$ reference $T$};
  \node[llm, right=0.68cm of vid] (llm) {LLM writes 3\\ODE model variants};
  \node[opt, right=of llm] (sid) {LM fit, stress test\\\& ensemble};
  \node[fix, right=of sid] (pol) {Fixed controller};
  \node[exe, below=1.05cm of pol] (exe) {Run on target:\\5 episodes};
  \node[fix, left=of exe] (log) {Sensor recordings\\\& diagnostics};
  \node[llm, left=of log] (rep) {LLM inspects\\prediction residuals};
  \node[draw=black!45, dashed, rounded corners=5pt, inner sep=9pt, fit=(llm) (sid) (pol) (exe) (log) (rep),
        label={[font=\scriptsize\bfseries, text=black!65, anchor=south west, xshift=4pt]north west:Repeat for $N$ cycles}] (cyc) {};
  \draw[arr] (vid) -- (llm);
  \draw[arr] (llm) -- (sid);
  \draw[arr] (sid) -- (pol);
  \draw[arr] (pol) -- (exe);
  \draw[arr] (exe) -- (log);
  \draw[arr] (log) -- (rep);
  \draw[arr] (log.north) -- node[lab, right, xshift=1pt] {data} (sid.south);
  \draw[arr] (rep.north) -- node[lab, right, xshift=1pt] {revised\\variants} (llm.south);
  \path let \p1 = (vid.west), \p2 = (cyc.east), \p3 = (cyc.south) in
        coordinate (leg) at ({0.5*(\x1+\x2)}, {\y3 - 0.45cm});
  \node[swatch, fill=orange!15] (s1) at ($(leg)+(-6.15cm,0)$) {};
  \node[font=\scriptsize, right=3pt of s1] (t1) {LLM (model only)};
  \node[swatch, fill=blue!10, right=12pt of t1] (s2) {};
  \node[font=\scriptsize, right=3pt of s2] (t2) {Gradient-based SysID};
  \node[swatch, fill=gray!12, right=12pt of t2] (s3) {};
  \node[font=\scriptsize, right=3pt of s3] (t3) {Fixed per task (shared)};
  \node[swatch, fill=green!12, right=12pt of t3] (s4) {};
  \node[font=\scriptsize, right=3pt of s4] (t4) {Target robot (MuJoCo)};
\end{tikzpicture}
\caption{Overview of the iterative modeling loop over $N$ cycles ($N = 6$ in our experiments). Task references, controllers, and evaluation contracts are fixed prior to all runs and shared across methods; the LLM authors only the dynamics model.}
\label{fig:loop}
\end{figure}
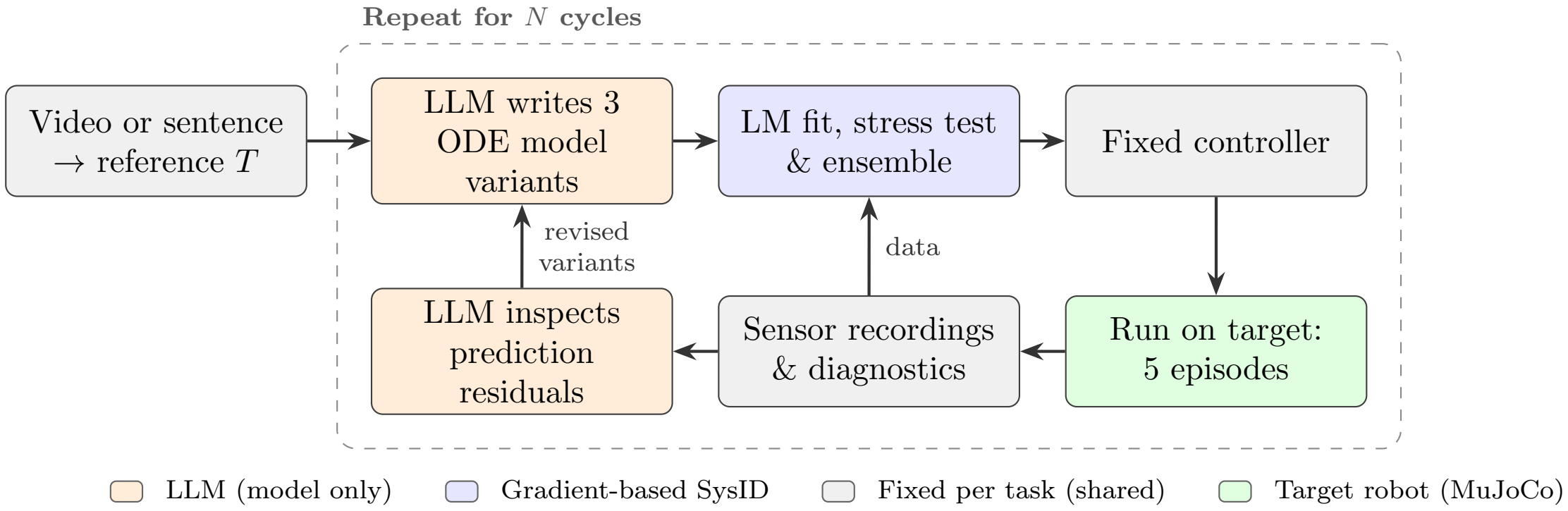

We ask whether a large language model (LLM) can automate that modeling step. Given a short video of a target behavior and the robot's datasheet, the LLM writes the robot's continuous-time dynamics as plain code covering rigid bodies, joint actuators, and smooth contacts with the ground or manipulated objects. The same framework also supports behavior extrapolation from a one-sentence description without a video, reusing models and recordings collected on earlier tasks. As shown in Figure~\ref{fig:loop}, the workflow alternates between identifying the model's constants from recorded robot trajectories, training or running a standard controller inside the fitted model, executing the controller on the target robot for a few short episodes, and letting the LLM revise the equations based on where predictions and recordings disagree. Evaluating both reinforcement learning (PPO~\cite{schulman2017ppo}) and online sampling-based planning (MPPI~\cite{williams2017mppi}) tests whether the synthesized models act as general dynamics surrogates across controller families.

Our central claim is that from a single video and a few thousand to a few tens of thousands of target steps, an LLM can write a physical model in which standard controllers approach their true-physics performance, where model-free reinforcement learning requires tens to hundreds of millions of steps. To attribute performance strictly to the dynamics model, the LLM writes only the model code. The reference motion, reward or planner design, controller settings, and evaluation metric are fixed per task before running any experiment and remain identical across our method, the true-physics ceiling, and a neural-network dynamics baseline fitted on the same data as an ablation (Section~\ref{sec:setup}).

Our empirical findings are fourfold:
\begin{enumerate}
  \item \textbf{Near-ceiling control from limited target data.} Across \nTasks{} tasks and three independent repetitions each, controllers trained or planned in the LLM-written models score close to the same controllers in true physics while using \ratioMin{}--\ratioMax{} times fewer target steps than model-free RL (Section~\ref{sec:close}).
  \item \textbf{Analytical equations outperform learned neural dynamics on identical data.} A neural-network ensemble fitted on the same recordings fails to produce working controllers. Although it achieves lower error on the training trajectories, it degrades sharply on out-of-distribution states and transfers poorly across tasks (Section~\ref{sec:nn}).
  \item \textbf{High simulation throughput.} Because the models capture only task-relevant physics, they run \speedGoMin{}--\speedGoMax{} times faster than GPU-accelerated MJX on the quadruped and \speedPandaMin{}--\speedPandaMax{} times faster than threaded CPU MuJoCo on the arm (Section~\ref{sec:speed}).
  \item \textbf{Better extrapolation to unseen states and behaviors.} Compared to the neural-network ensemble, the equation-based models maintain lower prediction error on unseen closed-loop trajectories and across unseen tasks without refitting. Reusing equations and recordings from earlier tasks also enables controlling a new language-specified behavior without a video (Sections~\ref{sec:close} and~\ref{sec:nn}).
\end{enumerate}

\section{Related Work}
\label{sec:related}
Recent work uses LLMs to synthesize executable code for several components of robot learning and decision-making pipelines~\cite{liang2023cap}. These approaches differ in what the LLM generates, where the physics comes from, and how the generated code is used downstream, as summarized in Table~\ref{tab:distinction}.

\begin{table}[t]
\centering
\caption{Comparison of approaches combining language models, dynamics modeling, and control, grouped by generated code, source of physics, and downstream use.}
\label{tab:distinction}
\small
\begin{tabular}{>{\raggedright}p{3.0cm}>{\raggedright}p{3.3cm}>{\raggedright}p{3.6cm}>{\raggedright\arraybackslash}p{4.6cm}}
\toprule
Line of work & LLM output & Source of physics & Downstream use \\
\midrule
Reward design~\cite{ma2023eureka,xie2024text2reward} & Reward function & Existing simulator & Policy training in that simulator \\
Code world models~\cite{tang2024worldcoder,dainese2024gifmcts} & Exact discrete transition rules & Exact symbolic rules (no continuous constants) & Planning in grid worlds and games \\
Equation discovery~\cite{shojaee2024} & Closed-form formula fitting a dataset & Static measurements & Data explanation rather than closed-loop control \\
Grey-box identification~\cite{ljung1999,bock1984} & None (human-authored equations) & Fitted physical constants & Control and state estimation \\
Simulator calibration~\cite{sobanbabu2025spi,qiu2026vid2sid,qiu2026swim2real} & None, or parameter updates via a VLM comparing videos & Existing simulator with tuned parameters & Reducing sim-to-real mismatch \\
Model-based RL~\cite{deisenroth2011,janner2019mbpo,hafner2023dreamerv3,hansen2024tdmpc2} & None (learned black-box dynamics) & Interaction data alone & Closed-loop control \\
\midrule
\textbf{This work} & \textbf{Continuous robot dynamics} (bodies, actuators, contacts) from a video & \textbf{LLM-written equations with constants fitted to limited robot data} & \textbf{Training and running standard controllers in place of a simulator} \\
\bottomrule
\end{tabular}
\end{table}

In this work, the LLM writes the simulator itself, and the controller trains exclusively inside that synthesized model. Reward-generation methods~\cite{ma2023eureka,xie2024text2reward} assume an accurate physics simulator is already available, whereas we assume none exists. Code world models~\cite{tang2024worldcoder,dainese2024gifmcts} synthesize exact transition rules for discrete environments with no unknown continuous parameters; robotic systems involve continuous rigid-body dynamics, actuator limits, and contact forces whose parameters must be estimated from data. Scientific equation discovery~\cite{shojaee2024} fits symbolic expressions to static datasets, whereas our models operate in closed loop, generate new trajectories through a controller, and are evaluated by closed-loop task execution on the target robot. Learning physical skills from video~\cite{peng2018sfv} reconstructs a reference motion from monocular video and imitates it with reinforcement learning inside an existing physics simulator; we likewise extract a reference from video, but no simulator of the target is available, so the LLM writes the model the controller trains in.

Our approach sits directly between classical grey-box system identification~\cite{ljung1999,bock1984} and model-based reinforcement learning~\cite{deisenroth2011,janner2019mbpo,hafner2023dreamerv3,hansen2024tdmpc2}. Classical grey-box identification retains strong physical inductive bias but depends on an expert to derive the equations; simulator calibration methods similarly assume a preexisting physics model and tune only its parameters through sampling~\cite{sobanbabu2025spi} or vision-language feedback~\cite{qiu2026vid2sid,qiu2026swim2real}. Conversely, black-box model-based RL removes manual modeling but requires far more interaction data to cover the state space. We replace the human modeler in grey-box identification with an LLM, use gradient-based identification to fit the parameters, and compare directly against a neural-network dynamics ensemble fitted to the exact same data (Section~\ref{sec:nn}).

Several standard tools underpin our pipeline. We use multiple shooting~\cite{bock1984} to condition parameter estimation on unstable dynamics, compliant spring-damper contact formulations~\cite{hunt1975} to maintain smooth gradients across impacts, and model ensembles~\cite{kurutach2018metrpo,rajeswaran2017epopt,chua2018pets} alongside parameter randomization~\cite{tobin2017dr,peng2018dr} to prevent policies from exploiting model inaccuracies~\cite{janner2019mbpo}. For locomotion and pushing tasks, our true-physics ceilings and policies use PPO~\cite{schulman2017ppo} with parallel GPU simulation (MuJoCo/MJX~\cite{todorov2012mujoco}, Brax~\cite{freeman2021brax}, and MuJoCo Playground~\cite{zakka2025playground}); grasping and stacking use the sampling-based MPPI planner~\cite{williams2017mppi}. For video trajectory extraction, we track keypoints in demonstration videos using CoTracker3~\cite{karaev2024}.

\section{Method}
\label{sec:method}
\paragraph{Problem formulation.}
Consider an unknown target robot with discrete-time dynamics $x_{t+1} = F_{\text{true}}(x_t, u_t)$ evolving at control period $\Delta t = 0.02$~s (50~Hz), where executing $F_{\text{true}}$ on the robot is expensive. Given a demonstration video (or a text description for behavior extrapolation) and the robot's datasheet, we first construct and freeze a task specification $T$ defining a reference trajectory, failure criteria, and task cost. Our goal is to synthesize an approximate continuous-time analytical model $\dot{x} = f_\alpha(x, u; \theta)$ parameterized by a discrete symbolic structure $\alpha$ (authored as executable code by the LLM) and a low-dimensional continuous parameter vector $\theta \in \Theta_\alpha \subset \mathbb{R}^{d_\alpha}$, such that a fixed controller $\pi$ trained or planned strictly inside $f_\alpha(x, u; \theta)$ achieves high task performance on $F_{\text{true}}$ with minimal target steps. Over $N$ cycles $k = 1, \dots, N$ ($N = 6$ in our experiments), the loop alternates between LLM structural search over $\alpha$, gradient-based parameter identification over $\theta$, fixed-controller synthesis over $\pi$, and five-episode rollout collection on $F_{\text{true}}$ (Figure~\ref{fig:loop} and Algorithm~\ref{alg:loop}).

\begin{figure}[htb]
\refstepcounter{alg}\label{alg:loop}
\centering
\small
\begin{tabular}{p{0.94\linewidth}}
\toprule
\textbf{Algorithm~\thealg:} Iterative LLM-authored physical modeling and control loop \\
\midrule
\textbf{Input:} Demonstration video (or text prompt), robot datasheet, frozen task spec $T$ and controller architecture $\pi$. \\
1.\ \ Extract and freeze reference from video (verified via replay check, Figure~\ref{fig:replay}), or synthesize once from text. \\
2.\ \ Initialize dataset $\mathcal{D}_0 \leftarrow \emptyset$ (or inherited recordings from prior tasks for language extrapolation). \\
3.\ \ \textbf{for} cycle $k = 1, \dots, N$ \textbf{do} \\
4.\ \ \hspace{1.2em} LLM writes three candidate ODE structures $\{\alpha_k^{(j)}\}_{j=1}^3$ with physical bounds and initial estimates $\theta_0^{(j)}$. \\
5.\ \ \hspace{1.2em} \textbf{if} $\mathcal{D}_{k-1} = \emptyset$ \textbf{then} set $\hat{\theta}_k^{(j)} \leftarrow \theta_0^{(j)}$ and form ensemble $\mathcal{E}_k$ from all stress-tested variants. \\
6.\ \ \hspace{1.2em} \textbf{else} hold out every second episode of cycle $k{-}1$; fit each $\alpha_k^{(j)}$ by Levenberg--Marquardt (Eq.~\ref{eq:sysid}) on the rest; \\
\hspace{2.7em} filter unstable variants; rank by held-out error ($10, 25$ steps); select winner $e^*$ and ensemble $\mathcal{E}_k$ ($\le 1.5\,e^*$); \\
\hspace{2.7em} refit all members of $\mathcal{E}_k$ on all clips in $\mathcal{D}_{k-1}$. \\
7.\ \ \hspace{1.2em} Train PPO over $\mathcal{E}_k$ with randomized $\theta$ (15 min), or instantiate staged MPPI on the primary model. \\
8.\ \ \hspace{1.2em} Execute $\pi_k$ for 5 episodes on $F_{\text{true}}$; append sensor-view recordings to $\mathcal{D}_k$; compute diagnostics for LLM. \\
9.\ \ \textbf{end for} \\
\textbf{Output:} Incumbent cycle $k^*$ ranked solely on its own target recordings using $T$. \\
\bottomrule
\end{tabular}
\end{figure}

\begin{figure}[tb]
\centering
\includegraphics[width=0.90\linewidth]{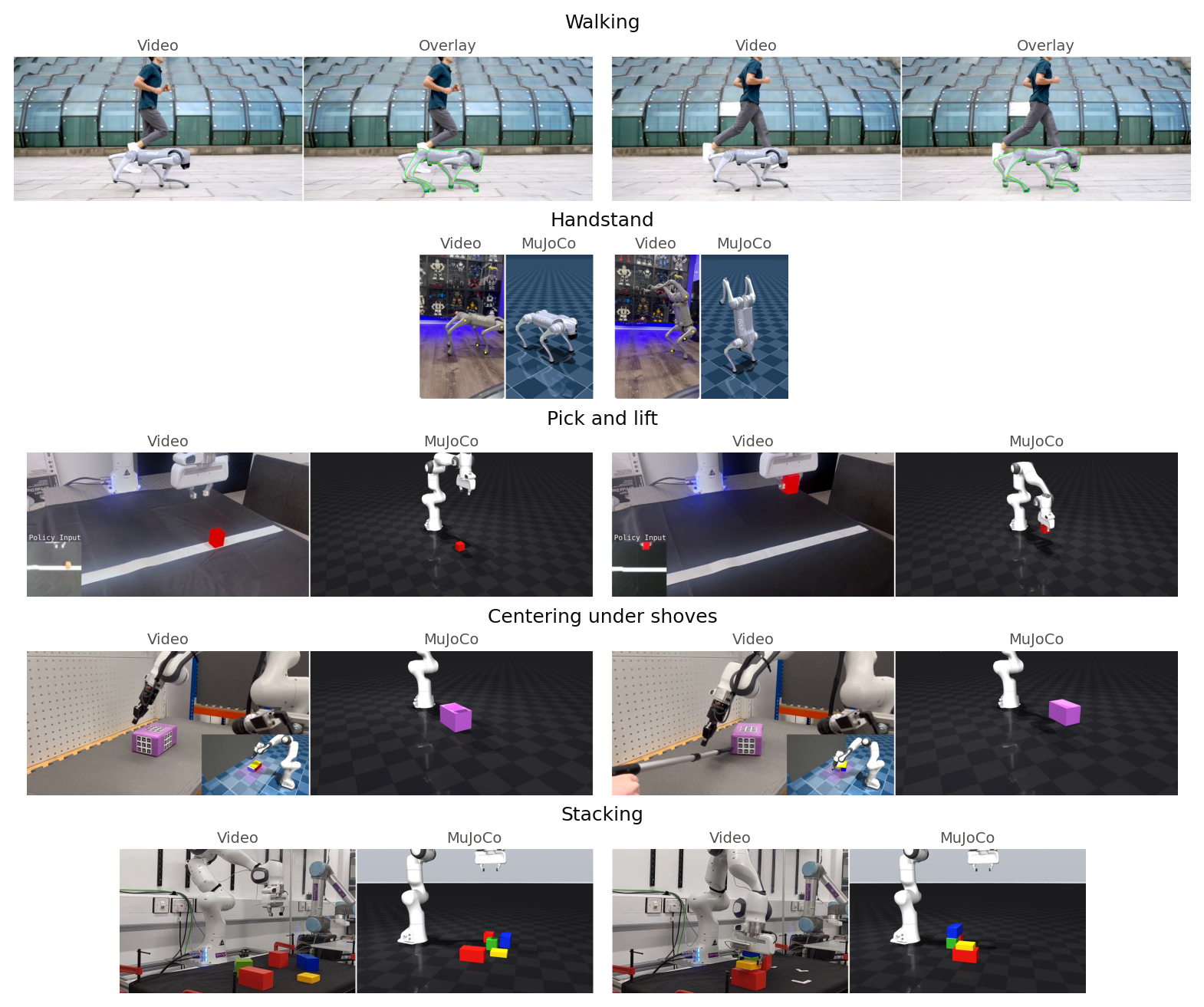}
\caption{Video-to-reference replay check across the five video tasks (two instants per task). Each pair shows an input video frame (left) next to the extracted reference pose (right): a wireframe overlay on the video frame for walking, and a kinematic MuJoCo render without physics simulation for the remaining tasks.}
\label{fig:replay}
\end{figure}

\paragraph{Video-to-reference extraction.}
Before modeling begins, we convert the task input (a demonstration video or a single-sentence description) into a frozen kinematic reference trajectory. The LLM also handles or assists with this step, writing the reference directly from text for language-specified behaviors and providing structural cues such as gait contact schedules for video extraction. For every video task, before freezing the reference, a replay check renders the extracted robot pose or object layout from the video's camera viewpoint and overlays it on the original frames without physics simulation (Figure~\ref{fig:replay}).

For the quadruped video tasks (walking and handstand), we track body and hip keypoints across frames using CoTracker3~\cite{karaev2024}, detect feet as dark regions assigned to legs via a contact schedule, set metric scale from the robot's published body length, and recover joint trajectories by inverse kinematics. On these clips, the replay check caught a swapped leg label in one video; once corrected, the overlaid trunk and legs align with the original frames. For the quadruped's language-specified half-turn jump, the LLM writes the reference trajectory once from the single-sentence prompt before the first cycle.

For the robot arm tasks (pick-and-lift, centering under shoves, and stacking), hand-annotated keypoints specify target object layouts and push timings. On these clips, the replay check caught an unreachable block layout in one video; after adjustment, the rendered objects match their observed positions on the table. Because the resulting reference is shared across all methods, it affects only whether the robot reproduces the demonstration rather than relative comparisons between dynamics models.

\paragraph{LLM model specification and diagnostics.}
In each cycle, the LLM writes a continuous-time state-space model $\dot{x} = f_\alpha(x, u; \theta)$ of the robot and any manipulated objects in pure JAX~\cite{bradbury2018jax}, integrated with fixed-step semi-implicit Euler substeps per 50~Hz control step to support GPU vectorization and exact parameter Jacobians. Unlike the initial video, which provides only coarse visual motion, we assume access to the target robot platform to execute short closed-loop episodes and log more accurate onboard sensor measurements (such as joint encoders, IMU readings, or object poses) alongside applied commands. The LLM receives the demonstration video (or sentence), the robot's datasheet, the sensor state layout, and, starting in cycle~2, structured diagnostics comparing its previous model against these target recordings. These diagnostics include (i) closed-loop rollouts of the cycle's controller inside the fitted model versus the target robot from identical starts to expose policy exploitation, (ii) 0.1~s (five-step) open-loop prediction bias and RMS error per state group on both previously fitted clips (structural mismatch) and fresh cycle recordings (extrapolation error), plus stance-foot slip velocity on the quadruped, and (iii) fitted parameter values, bound proximity, and Gauss--Newton parameter uncertainties from $(J^\top J)^{-1}$~\cite{ljung1999}. No ground-truth dynamics model is provided to the LLM; in simulation, the target simulator's MJCF file is withheld. The prompt enforces a six-step modeling protocol each cycle:
\begin{enumerate}
  \item \textbf{Motion analysis:} identify moving bodies, contact events, delays, actuator limits, temporal phases (such as gait cycles or pick-and-place stages), and quantities unobserved by the camera.
  \item \textbf{Control hypothesis:} specify the physical meaning of the joint command $u$ (position targets tracked by joint PD controllers), the control frequency, and the joint and torque limits from the datasheet.
  \item \textbf{Minimal analytical dynamics:} implement the state vector, equations of motion, actuator torque law, and smooth spring-damper contacts with smoothed Coulomb friction. Learned black-box layers, contact schedules, and hard branches are disallowed so forward-mode Jacobians remain well-defined through touchdown and lift-off during parameter identification.
  \item \textbf{Physical parameterization:} assign every constant $\theta_i$ a unit, physical interpretation, initial estimate, and plausible bounds, along with inline notes linking each state, input, constant, and force term to the aspect of motion it explains.
  \item \textbf{Hypothesis-driven variants:} propose three complete model variants per cycle, each testing a distinct physical hypothesis (such as alternative contact laws for a landing residual).
  \item \textbf{Diagnostic reporting:} summarize fitting errors and classify each term as confirmed, acting differently than intended, or unidentifiable. From cycle~2 onward, every structural change must target a specific measured residual, prioritizing errors present on the fitted recordings (structural mismatch) before adding new complexity.
\end{enumerate}

\paragraph{Parameter identification, observability, and ensemble selection.}
To keep physical constants within plausible bounds during optimization, we map each unconstrained variable $\phi_i \in \mathbb{R}$ smoothly into $[\theta_{i,\min}, \theta_{i,\max}]$ through a sigmoid (on a linear or log scale), defining normalized parameter coordinates $z(\phi) = \sigma(\phi) \in (0, 1)^d$. To fit $\phi$ on recorded target trajectories without unstable rollouts diverging over long episodes, we use multiple shooting~\cite{bock1984}: each recorded clip $c$ is split into short $H$-step segments starting from the measured states $x^{\mathrm{obs}}_{c, sH}$, fitted first over $H = 10$ steps (0.2~s) and then over $H = 25$ steps (0.5~s). On each segment $s$, we roll the model out open-loop under the logged commands $u$ to produce predicted states $\hat{x}_{c,s,t}(\phi)$ and minimize the nonlinear least-squares objective by damped Levenberg--Marquardt~\cite{levenberg1944,marquardt1963} using exact forward-mode Jacobians:
\begin{equation}
\begin{aligned}
  \mathcal{L}(\phi)
  &= \sum_{c,s} \sum_{t=1}^{H} \left(
    \left\| W_x \big(\hat{x}_{c,s,t}(\phi) - x^{\mathrm{obs}}_{c,sH+t}\big) \right\|_2^2
    + \sum_{k} \left\| W_{c,k} \big(h_k(\hat{x}_{c,s,t}(\phi)) - y_{c,k,sH+t}\big) \right\|_2^2
  \right) \\
  &\quad + \left\| \Sigma_0^{-1} \big(z(\phi) - z_0\big) \right\|_2^2,
\end{aligned}
  \label{eq:sysid}
\end{equation}
where $W_x$ normalizes state residuals by characteristic state scales and masks unmeasured states, $h_k$ and $y_{c,k}$ denote optional auxiliary observations with per-clip weights $W_{c,k}$, and the final term applies a soft quadratic prior ($\Sigma_0 = 0.3\,I$) pulling normalized parameters toward the LLM's initial estimates $z_0$ to prevent unphysical drift under sparse data. Identification, variant selection, and diagnostics operate only on the sensor observations available for each robot (Section~\ref{sec:setup}).

To select among the three proposed variants each cycle, we hold out every second episode from the newest execution cycle and fit all three variants in parallel on the remaining trajectories. Each fitted variant undergoes a stability stress test (64 rollouts of 50 steps from perturbed and extreme contact states under random commands, requiring at least 95\% finite trajectories) and is scored by its mean normalized open-loop prediction error on the held-out episodes over 10- and 25-step horizons. The stable variant with the lowest held-out error $e^*$ becomes the round's primary model, and all stable variants with error at most $1.5\,e^*$ form an ensemble (up to three members). Every selected ensemble member is then refitted on all available recordings. In cycle~1, when no target data from the current task exist yet, video tasks initialize $\theta$ at the LLM's initial guesses, while the language-specified jump refits on inherited execution recordings from walking and handstand.

\paragraph{Controller optimization and incumbent selection.}
The controller family is fixed per task to match its control structure (Section~\ref{sec:setup}). Dynamic locomotion and continuous pushing tasks require reactive whole-body feedback and use PPO~\cite{schulman2017ppo}, trained over a fixed per-cycle training budget across all ensemble members (starting from the previous incumbent policy, with a parallel fresh-start exploration split) under log-normal parameter randomization around fitted constants ($\sigma_\theta \in [0.15, 0.30]$)~\cite{tobin2017dr,peng2018dr}. Multi-stage grasping and stacking tasks involve long-horizon precision sub-goals and use a staged MPPI planner~\cite{williams2017mppi} that samples $K = 96$ knot-interpolated end-effector paths over $H = 12$ steps (0.24~s), maps them through fixed inverse kinematics, and rolls them out directly inside the primary fitted model at every control step. At the end of each cycle, the controller runs for five episodes on the target robot, and those recordings enter the next cycle's fit. After $N$ cycles, each run submits its incumbent cycle, chosen strictly from its own five-episode target recordings using the frozen task spec $T$ (ranked lexicographically by success levels reached, mean task metric with falls scored 0, surviving episode fraction, survival duration, and negative mean task cost), without re-simulating or accessing the hidden evaluation. Full identification, controller, and baseline hyperparameters are listed in Appendix~\ref{app:details}.

\section{Experimental Setup}
\label{sec:setup}
\paragraph{Tasks and robots.}
We evaluate on six tasks spanning two simulated robots from MuJoCo Menagerie~\cite{menagerie}: the 12-DoF Unitree Go2 quadruped and the 7-DoF Franka Panda arm with a parallel gripper, with three tasks per robot (Table~\ref{tab:tasks}). Five tasks use demonstration videos and one uses a single-sentence description.

\noindent\textbf{Unitree Go2 quadruped (three tasks):}
\begin{itemize}
  \item \textbf{Walking:} a fast trot from a sub-2~s Unitree promotional video, requiring the robot to trot upright and track straight at the demonstrated forward speed.
  \item \textbf{Handstand:} an inverted balance maneuver from a handheld phone video, requiring the robot to pitch onto its front legs, hold the inverted pose, and return to all fours.
  \item \textbf{Half-turn jump:} a behavior-extrapolation task with no video, specified by a single sentence (``crouch, jump, rotate 180 degrees clockwise once in the air, land on all four feet and stand still'') and initialized in cycle~1 from the walking and handstand models and their recordings.
\end{itemize}

\noindent\textbf{Franka Panda arm (three tasks):}
\begin{itemize}
  \item \textbf{Pick and lift:} grasping a cube and holding it at a target height, extracted from a MuJoCo Playground video~\cite{zakka2025playground}.
  \item \textbf{Centering under shoves:} pushing a box back to a centered, aligned pose on the table after repeated external shoves, extracted from a lab video.
  \item \textbf{Stacking:} picking and stacking four blocks in order onto a base and leaving the scene at rest with the gripper clear, extracted from a lab video.
\end{itemize}

\begin{table}[htb]
\centering
\caption{Evaluation tasks and scoring definitions. Scores lie in $[0, 1]$ and are averaged over 10 episodes from the robot's home pose. Tolerances use a linear ramp from full credit at the threshold to zero at twice the threshold; falls score 0.}
\label{tab:tasks}
\small
\begin{tabular}{>{\raggedright}p{2.4cm}>{\raggedright}p{2.4cm}l>{\raggedright}p{1.6cm}>{\raggedright\arraybackslash}p{6.0cm}}
\toprule
Task & Input & Controller & Episode & Evaluation score \\
\midrule
Walking & Video (side view) & PPO & 4 s & Forward speed relative to video speed; must trot, stay upright, and track straight \\
Handstand & Video (phone) & PPO & 5 s & Inverted hold duration relative to video hold; must return to all fours \\
Half-turn jump & One sentence & PPO & 3 s & Fraction of a clockwise $180^\circ$ turn with at least $60^\circ$ in flight; must land, stand still, and stay within 0.5 m \\
Pick and lift & Video & Planner & 6 s & Fraction of the final 2 s with cube within 2.5 cm of target height \\
Centering under shoves & Video & PPO & 30 s & Fraction of five checkpoints with box centered and aligned after four shoves \\
Stacking & Video & Planner & 50 s & Fraction of four blocks placed in order, scene at rest, and gripper clear \\
\bottomrule
\end{tabular}
\end{table}

\paragraph{Sensor observations.}
On all three quadruped tasks, identification, variant selection, and diagnostics receive a realistic onboard hardware sensor view rather than noiseless simulator states: white sensor noise on joint encoders, IMU attitude, and angular rates; white noise plus per-clip constant bias on kinematic-IMU estimates of trunk height and linear velocity; and zero loss weight on unobserved global horizontal coordinates $(x, y)$ (no motion capture; details in Appendix~\ref{app:details}). On the tabletop arm tasks, recordings contain noiseless joint states and object poses directly from the simulator, corresponding to joint encoders paired with idealized tabletop pose tracking.

\paragraph{Fixed per-task components.}
Only the dynamics model varies between runs and baselines. All remaining task elements were frozen before running the repetitions and came from the following sources:
\begin{itemize}
  \item \textbf{Reference motion:} extracted from the video by the pipeline in Section~\ref{sec:method} with human-verified labels; for the jump, authored once by the LLM from the text prompt.
  \item \textbf{Reward and policy configuration:} for walking, handstand, and centering, observation maps, action mappings, rewards, and PPO settings were taken from earlier development runs of the loop where an LLM agent wrote them; we kept the configuration from the highest-scoring development run. For the jump, we tuned the reward and action map over several logged trials until true-physics PPO succeeded.
  \item \textbf{Sampling planners:} for pick-and-lift and stacking, we authored the MPPI planners (reference-derived stages, sub-goal costs, end-effector sampling, and fixed inverse kinematics) over roughly ten single-episode iterations and bounded true-physics ceiling checks, with every edit logged.
  \item \textbf{Stacking target layout:} measured from the video's final frame and adjusted so blocks align to a grid with finger clearance between adjacent pieces.
  \item \textbf{Hidden evaluation contracts:} defined from each video's measured quantities (Table~\ref{tab:tasks}), calibrated so a stationary robot scores near 0 and the reference motion scores high, and hidden from every run.
\end{itemize}
None of these components changed during the experimental repetitions. We fixed these reward and controller configurations beforehand solely to perform a fair, controlled evaluation of the dynamics-modeling method. Doing so isolates the dynamics model as the only variable across all methods, analogous to standard RL benchmarks that provide fixed rewards and tuned controller implementations~\cite{brockman2016gym,tassa2018dmc}.

\paragraph{Execution protocol.}
We ran three independent repetitions from scratch per task (six cycles each) using Claude Opus~5.5 as the LLM on a single desktop equipped with an 8~GB RTX~3070 GPU. Each run executes in a blind sandbox with no access to evaluation code, hidden scores, or the target MuJoCo XML files. Target steps count 50~Hz control steps executed on the target robot during data collection; evaluation episodes are excluded.

\paragraph{Baselines.}
The \emph{true-physics ceiling} runs the identical controller directly in true physics: PPO in MJX for the quadruped tasks or multi-threaded CPU MuJoCo for the arm pushing task (where multiple contacts on the gripper finger meshes exceed MJX GPU memory limits), stopped at convergence or 8 hours, and the identical MPPI planner with MuJoCo as its dynamics predictor for grasping tasks. On PPO tasks, this ceiling run is also the \emph{model-free RL data baseline}, counting every simulator step used during training. The \emph{neural-network dynamics baseline} uses a standard MBPO-style ensemble of three MLPs (three 256-unit SiLU hidden layers) predicting smoothly bounded one-step state increments from standardized states and normalized commands~\cite{chua2018pets,janner2019mbpo}, with unobserved horizontal positions integrated from predicted velocities. Each member is trained from an independent bootstrap and seed via Adam on 1-step followed by 10-step open-loop rollout loss using the exact sensor-view recordings available at each run's submitted cycle (Rep.~1), with held-out early stopping within the matched fitting budget, and paired with the identical PPO (all members) or MPPI (ensemble mean) controller (details in Appendix~\ref{app:details}).

\section{Results}
\label{sec:results}

\subsection{Task Performance and Sample Efficiency}
\label{sec:close}

\begin{figure}[t]
\centering
\includegraphics[width=0.92\linewidth]{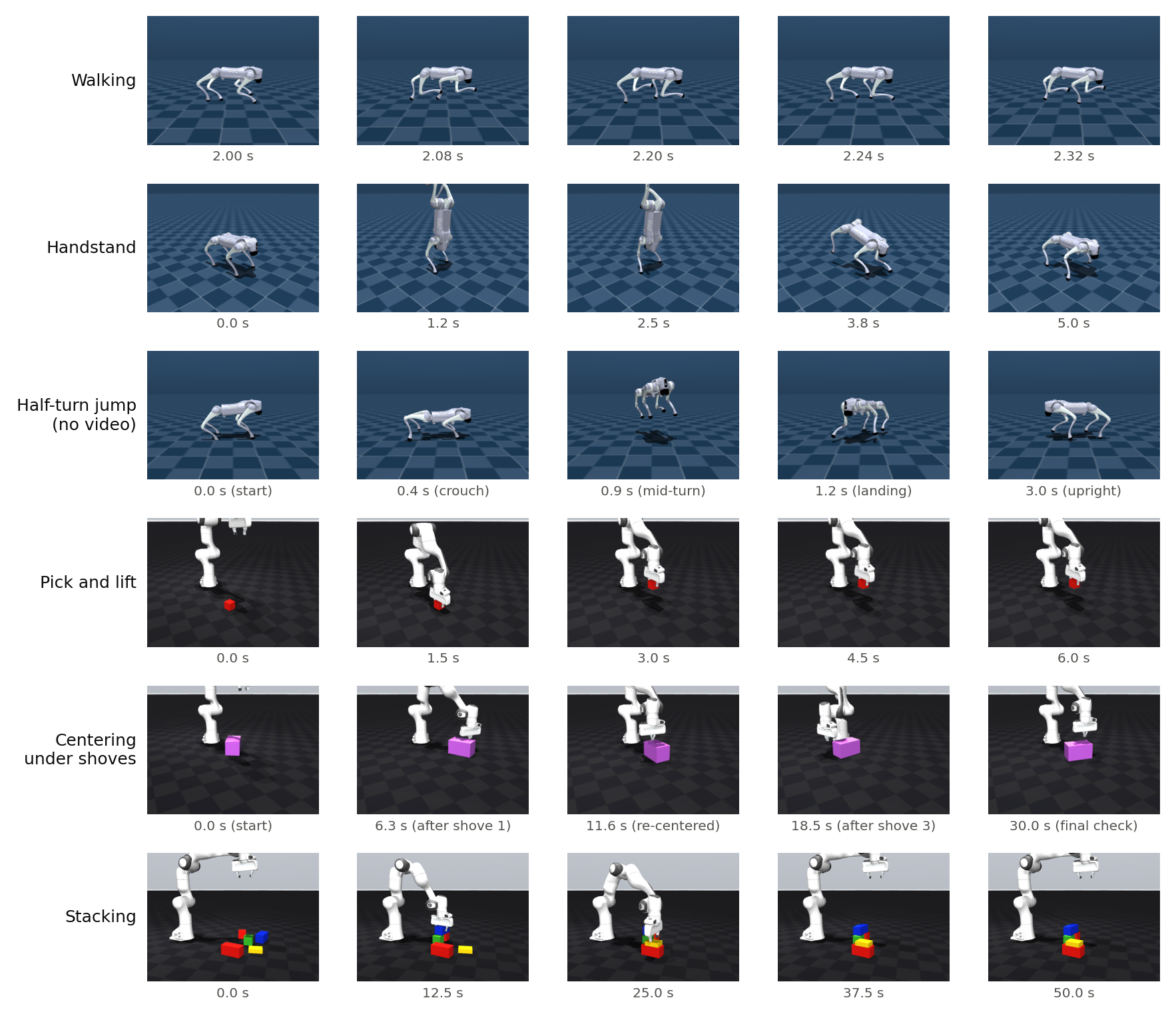}
\caption{Frames from one representative evaluation episode per task (Rep.~1) executed in MuJoCo by the controller trained or planned in the LLM-written model. Timestamps appear beneath each frame, with phase labels for the half-turn jump and centering under shoves.}
\label{fig:traj}
\end{figure}

We first test whether controllers trained or planned inside the LLM-written models match their true-physics ceiling across all six tasks, and how many target environment steps they require relative to model-free RL (Tables~\ref{tab:scores} and~\ref{tab:steps}; representative rollouts in Figure~\ref{fig:traj}).

\begin{table}[htb]
\centering
\caption{Evaluation scores (0 to 1) of the selected cycle for each repetition, compared with the neural-network dynamics ensemble (Rep.~1) and the true-physics ceiling. Asterisk indicates the language-specified task without a video.}
\label{tab:scores}
\small
\begin{tabular}{llllllll}
\toprule
Task & Controller & Rep. 1 & Rep. 2 & Rep. 3 & Median & NN model & Ceiling \\
\midrule
Walking & PPO & 0.82 & 0.82 & 0.74 & 0.82 & 0.00 & 0.93 \\
Handstand & PPO & 1.00 & 1.00 & 0.00 & 1.00 & 0.00 & 1.00 \\
Half-turn jump$^*$ & PPO & 0.89 & 0.84 & 0.87 & 0.87 & 0.00 & 0.94 \\
Pick and lift & planner & 0.94 & 1.00 & 1.00 & 1.00 & 0.00 & 1.00 \\
Centering under shoves & PPO & 0.82 & 0.49 & 0.80 & 0.80 & 0.02 & 0.86 \\
Stacking & planner & 0.94 & 1.00 & 0.97 & 0.97 & 0.00 & 1.00 \\
\bottomrule
\end{tabular}

\end{table}

Across all three repetitions, controllers using the LLM-written models score within 0.2 of the true-physics ceiling in \nClose{} of \nRuns{} runs, matching or nearly matching the ceiling on handstand, pick-and-lift, and stacking. The language-specified half-turn jump behaves comparably to the video tasks: every repetition jumps, rotates in flight, and lands upright, and one repetition already succeeds in cycle~1 using a model initialized solely from walking and handstand data. Per-cycle trajectories in Appendix Table~\ref{tab:cycles} also provide a built-in zero-data ablation: in cycle~1 (zero target steps, using only the LLM's initial equations and datasheet estimates), most runs score 0.00 (all handstand runs, two of three pick-and-lift and stacking runs, and near 0 on centering), confirming that LLM physical priors alone are insufficient without closed-loop parameter fitting and iterative revision. Only two runs fall short after six cycles (handstand Rep.~3 at \moreHsBefore{} and centering Rep.~2 at \moreCtrBefore{}). As we show in Section~\ref{sec:budget}, these two low scores are caused by the fixed per-cycle policy training budget rather than model error: extending PPO training on the unchanged final models recovers both runs to match the remaining repetitions.

\begin{table}[htb]
\centering
\caption{Target environment steps and wall-clock hours for our method against PPO in true physics. Ours: median and range across three repetitions up to the selected cycle, including LLM generation time. RL: first checkpoint at or above our median score (15-minute checkpoint spacing, hence upper bounds) and steps to peak score.}
\label{tab:steps}
\small
\resizebox{\linewidth}{!}{
\begin{tabular}{lllllll}
\toprule
Task & Ours: target steps & Ours: hours & RL: steps to our score & RL: hours & Fewer steps & RL: steps to its best \\
\midrule
Walking & 5.0 k (4.1 k-5.0 k) & 3.8 & 88 M & 1.3 & 17,521x & 353 M (0.93) \\
Handstand & 3.0 k (2.2 k-4.8 k) & 2.4 & 192 M & 3.3 & 65,132x & 192 M (1.00) \\
Half-turn jump$^*$ & 3.0 k (0-4.5 k) & 3.4 & 157 M & 2.3 & 52,224x & 210 M (0.94) \\
Pick and lift & 7.5 k (6.0 k-7.5 k) & 3.0 & no training (planner) & - & - & - \\
Centering under shoves & 36.9 k (21.9 k-37.2 k) & 3.1 & 610 M & 6.3 & 16,521x & 693 M (0.86) \\
Stacking & 37.5 k (12.5 k-50.0 k) & 4.8 & no training (planner) & - & - & - \\
\bottomrule
\end{tabular}
}
\end{table}

Table~\ref{tab:steps} compares target environment steps and wall-clock time against model-free PPO in true physics. Across tasks, our runs collect \oursStepsMin{}--\oursStepsMax{} target steps, whereas true-physics PPO requires \rlStepsMin{}--\rlStepsMax{} steps to reach the same median score, corresponding to \ratioMin{}--\ratioMax{} times fewer steps on the robot. Because RL checkpoints are saved roughly every 15 minutes, the reported RL step counts and resulting ratios are upper bounds. Total wall-clock times are similar (a few hours per task) because the ceiling simulates thousands of parallel robots on a GPU; on physical hardware where interaction occurs in real time, target environment steps govern feasibility. On pick-and-lift and stacking, there is no model-free training baseline because MPPI queries a dynamics model online at every step; without a predictive model, the planner scores 0 on both tasks.

\subsection{Controller Budget vs. Model Accuracy}
\label{sec:budget}

We next test whether the two underperforming runs failed because of dynamics model error or because the fixed 15-minute per-cycle RL training budget was too short. Specifically, handstand Rep.~3 scored \moreHsBefore{} and centering Rep.~2 scored \moreCtrBefore{}. Diagnostic logs showed that both models predicted the target robot accurately. On handstand Rep.~3, model pitch predictions stayed within a degree of MuJoCo while the policy leaned back and dropped early in all six cycles; on centering Rep.~2, PPO failed to improve over its previous checkpoint within the 15-minute per-cycle window.

To separate model error from controller optimization limits, we froze each run's final-cycle model and policy and resumed PPO training for two hours without collecting new data or refitting the dynamics (Table~\ref{tab:more}). Both weak runs recovered to match the other repetitions: handstand Rep.~3 rose from \moreHsBefore{} to \moreHsAfter{} within one hour, and centering Rep.~2 improved from \moreCtrBefore{} to \moreCtrAfter{}. Thus, the dynamics models were already sufficient, and the bottleneck was the fixed 15-minute per-cycle RL budget. True-physics PPO exhibits the same plateau behavior on handstand and jump, remaining near zero before discovering the maneuver. Centering checkpoints also fluctuate by roughly 0.1 across evaluations, establishing a noise floor when reading individual scores on that task.

\begin{table}[htb]
\centering
\caption{Extended controller training on the final cycle's unchanged model and policy (two hours total vs. 15 minutes per cycle), with no new data or model refitting, evaluated every 15 minutes.}
\label{tab:more}
\small
\setlength{\tabcolsep}{5pt}
\begin{tabular}{llllllll}
\toprule
Task & Rep. & Handed in & Start (last cycle) & +30 min & +1 h & +2 h & Range from 1 h \\
\midrule
Handstand & 1 & 1.00 & 1.00 & 1.00 & 1.00 & 1.00 & 0.90-1.00 \\
 & 2 & 1.00 & 1.00 & 1.00 & 1.00 & 1.00 & 1.00-1.00 \\
 & 3 & 0.00 & 0.00 & 0.00 & 1.00 & 1.00 & 1.00-1.00 \\
Centering under shoves & 1 & 0.82 & 0.82 & 0.72 & 0.59 & 0.72 & 0.48-0.83 \\
 & 2 & 0.49 & 0.34 & 0.46 & 0.78 & 0.75 & 0.61-0.78 \\
 & 3 & 0.80 & 0.80 & 0.83 & 0.81 & 0.92 & 0.81-0.99 \\
\bottomrule
\end{tabular}

\end{table}

\subsection{Comparison with Learned Neural Dynamics}
\label{sec:nn}

To test whether analytical equation structure is necessary when target data are scarce, we replace the LLM-written equations with a neural-network dynamics ensemble fitted to the exact same recordings under matched fitting and controller budgets. Across all six tasks, the neural ensemble scores at most \nnMax{} (Table~\ref{tab:scores}). Inside the neural surrogate, the learned policies appear successful (for example, the handstand policy never falls in simulation), yet on the target robot they collapse within roughly a second or miss the cube. The controller systematically exploits regions where the black-box dynamics err, even though the baseline uses standard techniques to counter model exploitation, such as an ensemble of dynamics models~\cite{kurutach2018metrpo,chua2018pets,janner2019mbpo}.

\begin{figure}[htb]
\centering
\includegraphics[width=\linewidth]{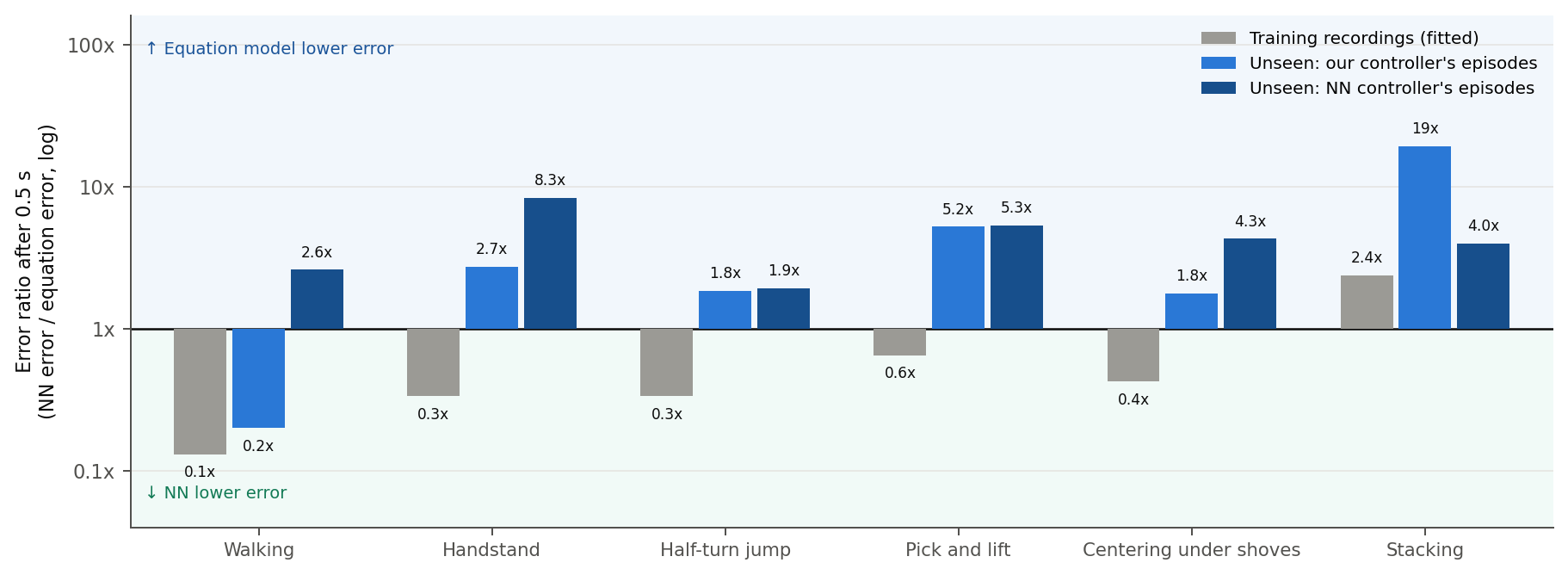}
\caption{Ratio of 0.5~s open-loop prediction error (neural-network ensemble divided by equation-based model, log scale) at each run's submitted cycle (Rep.~1), anchored at 1x. Upward bars (above 1x) indicate lower error for the equation-based model; downward bars (below 1x) indicate lower error for the neural network. Gray: fitted training recordings; light blue: unseen episodes from our controller; dark blue: unseen episodes from the neural-network controller.}
\label{fig:ood}
\end{figure}

Open-loop prediction errors explain this failure (Figure~\ref{fig:ood}). We roll both models forward for 0.5~s from logged states under logged commands across three trajectory sets: the fitted training clips, evaluation episodes from our controller, and evaluation episodes from the neural-network controller (neither model saw either evaluation set). On the training recordings, the neural network achieves lower error on \oodTrainNN{} of \oodTasks{} tasks due to its much higher parameter capacity. On unseen evaluation trajectories, however, the equation-based model wins \oodWins{} of \oodTotal{} comparisons. Moving from training data to unseen rollouts increases our model's error by a median factor of \growOursMed{}, compared to \growNNMed{} (and up to \growNNMax{}) for the neural network. The sole unseen comparison won by the neural network is walking under our own controller, whose final-cycle evaluation states closely overlap the training clips generated by nearly the same policy. Appendix Figure~\ref{fig:errdata} further tracks evaluation prediction error across cycles as data accumulates.

\begin{figure}[htb]
\centering
\includegraphics[width=\linewidth]{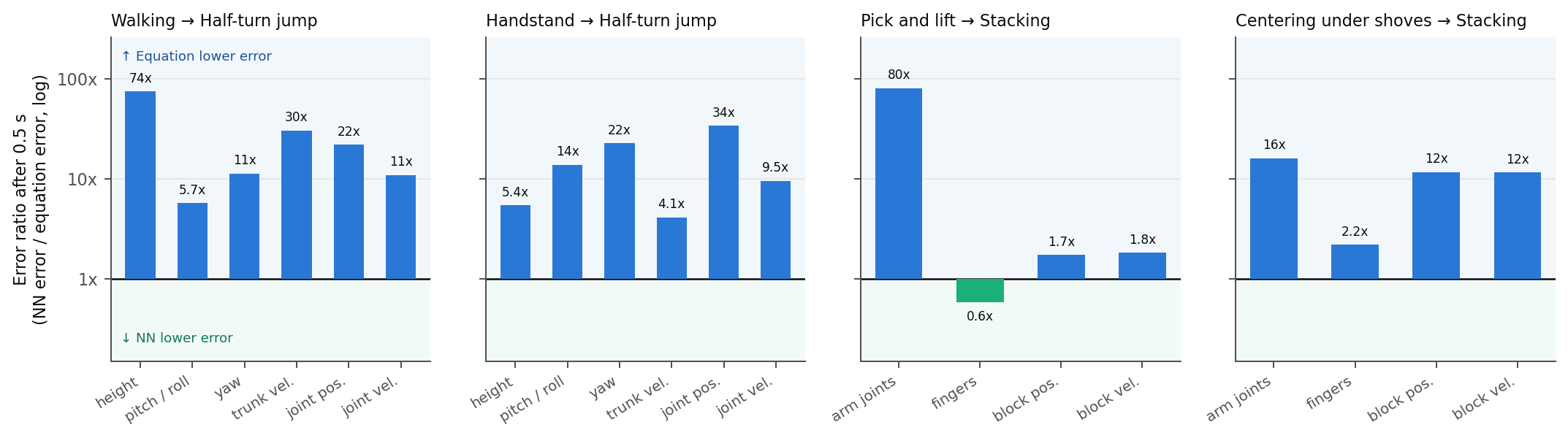}
\caption{Cross-task 0.5~s open-loop prediction error ratio (neural-network ensemble divided by equation-based model, log scale) per state group when evaluating models from known tasks on recordings of an unseen task without refitting, anchored at 1x. Upward blue bars indicate lower error for the equation-based model; downward green bars indicate lower error for the neural network.}
\label{fig:transfer}
\end{figure}

The generalization gap widens further under task transfer. Evaluating models fitted for walking and handstand on recordings of the half-turn jump, and models fitted for pick-and-lift and centering on stacking, without any data from the new tasks, our equation-based models achieve lower error in \trWins{} of \trTotal{} state groups by a median factor of \trMed{} (Figure~\ref{fig:transfer}).

These prediction gaps follow directly from model-based control theory under covariate shift~\cite{janner2019mbpo}. Optimizing a policy inside a learned dynamics model alters the closed-loop state-action visitation distribution away from the training trajectories, and the return discrepancy $|J_{\text{true}}(\pi) - J_{\hat{f}}(\pi)|$ grows with model error evaluated under the new policy's distribution rather than the training distribution. Because an unconstrained MLP has orders of magnitude more free parameters than the collected trajectories constrain, it achieves low in-distribution error yet suffers unbounded error outside the training support, allowing PPO or MPPI to discover hallucinated high-reward transitions. By contrast, an LLM-authored ODE restricts the hypothesis space to a low-dimensional manifold satisfying global physical invariants: rigid-body momentum balance, kinematic Jacobians, passive dissipation, bounded actuator torques, and non-negative unilateral normal forces, consistent with prior evidence that physics-structured dynamics models extrapolate better than unconstrained networks~\cite{lutter2019delan,greydanus2019hnn}. Parameter inaccuracies then produce smooth, bounded residuals across unseen states and tasks, which parameter randomization during PPO training can absorb~\cite{peng2018dr}.

\subsection{Structure, Physical Fidelity, and Iterative Refinement}
\label{sec:wrote}

We next inspect the synthesized models themselves: what physical structure the LLM writes, how closely fitted constants recover hidden simulator parameters post hoc, and how prediction residuals guide structural edits across cycles. Across all 18 runs, the LLM produces structurally consistent physical models (Table~\ref{tab:models}): rigid-body dynamics driven by torque-limited joint actuators and smooth spring-damper contacts, parameterized by \thMin{}--\thMax{} constants in \locMin{}--\locMax{} lines of code (including comments). Manipulation models contain more constants because they include gripper fingers and object-table or object-object contacts. The LLM modified model structure (adding or removing parameters) in one to five of the six cycles, and few fitted parameters terminated at a bound, indicating that the LLM's initial parameter ranges rarely constrained identification.

\begin{table}[htb]
\centering
\caption{Summary of the selected LLM-written models per task (range across three repetitions): state dimension (robot plus free objects), parameter count, non-empty lines of code including comments, parameters at bounds, and cycles with structural edits.}
\label{tab:models}
\small
\begin{tabular}{llllll}
\toprule
Task & States & Constants & Lines of code & Constants at a bound & Structure changes \\
\midrule
Walking & 36 & 20-26 & 394-508 & 0 & 2-5 \\
Handstand & 36 & 19-23 & 335-433 & 0 & 3-5 \\
Half-turn jump$^*$ & 36 & 20-24 & 362-516 & 0-1 & 1-3 \\
Pick and lift & 29 & 47-57 & 328-369 & 0-2 & 4 \\
Centering under shoves & 29 & 31-39 & 290-329 & 0-3 & 2-4 \\
Stacking & 81 & 29-47 & 393-517 & 0 & 3 \\
\bottomrule
\end{tabular}

\end{table}

Walking Rep.~1 illustrates the resulting equations in detail. Over six cycles, the LLM constructed a floating trunk with 12 actuated joints, point masses at each thigh and calf midpoint, and spherical rolling feet:
\begin{equation*}
M(q)\,\dot\nu = \sum_i J_i^\top m_i\,(g - a_i) - \omega \times I_b\,\omega + \sum_k J_{\text{foot},k}^\top F_k + \tau.
\end{equation*}
Each actuator tracks its position command with PD gains and smooth torque saturation, $\tau = \tau_{\max}\, s\big((K_p(u - q) - K_d\,\dot q)/\tau_{\max}\big)$ where $s(y) = y/(1+y^4)^{1/4}$, minus passive joint damping and drag. Ground normal forces follow a branchless softplus spring-damper, $F_n = \text{softplus}(k\,p + c\,\dot p)$ for penetration depth $p$, paired with smoothed Coulomb friction. Figure~\ref{fig:code} reproduces two excerpts of the generated code verbatim alongside the LLM's physical annotations.

\begin{figure}[htb]
\centering
\fbox{\begin{minipage}{0.97\linewidth}
\begin{Verbatim}
    "b_j": _p(0.3, 0.01, 3.0, "N m s/rad", "target",
              "[interp] passive joint damping (gearbox, bearings) acting even when the "
              "motor saturates: joint lag at running speeds, less effective push at high joint speed"),
    ...
def normal_force(pen, pen_d, th):
    """[interp] smooth spring-damper ground: k*pen supports the weight (mm penetration), c*pen_d dissipates
    the touchdown impact; softplus keeps it >= 0 and smooth through lift-off (no contact flags)."""
    return F_SCALE * jax.nn.softplus((th["k"] * pen + th["c"] * pen_d) / F_SCALE)


def motor_torque(q, qd, u_t, tmax, th):
    """[interp] the joint PD loop of the Go2's motor drivers tracking the 50 Hz targets, with the motor's
    torque limit."""
    # [interp] gearbox losses: lag and a constant drag
    passive = th["b_j"] * qd + th["f_j"] * jnp.tanh(qd / 0.1)
    return _sat(th["Kp"] * (u_t - q) - th["Kd"] * qd, tmax) - passive

\end{Verbatim}
\end{minipage}}
\caption{Excerpts from the cycle-6 walking model authored by the LLM (Rep.~1, long lines wrapped): a parameter declaration with its physical annotation, the smooth ground normal force, and the motor torque function.}
\label{fig:code}
\end{figure}

\begin{table}[htb]
\centering
\caption{Physical constants in the walking model (Rep.~1): initial estimate proposed by the LLM, fitted value after cycle~6, and true MuJoCo parameter (read only after all runs for post-hoc comparison).}
\label{tab:theta}
\small
\begin{tabular}{lllll}
\toprule
Constant & LLM's first value & Fitted (v6) & Target (MuJoCo) & Fitted vs target \\
\midrule
total mass (kg) & 12.6 & 14.8 & 15.2 & -2\% \\
thigh length (m) & 0.213 & 0.216 & 0.213 & +1\% \\
calf length (m) & 0.213 & 0.215 & 0.213 & +1\% \\
hip offset, forward (m) & 0.187 & 0.179 & 0.193 & -7\% \\
hip offset, sideways (m) & 0.047 & 0.046 & 0.046 & -1\% \\
abduction lever (m) & 0.095 & 0.102 & 0.096 & +7\% \\
foot radius (m) & 0.020 & 0.020 & 0.018 & +12\% \\
motor stiffness Kp (N\,m/rad) & 50.0 & 56.0 & 50.0 & +12\% \\
joint damping (N\,m\,s/rad) & 0.30 & 1.85 & 2.00 & -7\% \\
motor damping Kd (N\,m\,s/rad) & 1.50 & 1.29 & 0.50 & +158\% \\
torque limit, hip and thigh (N\,m) & 24.0 & 27.0 & 24.0 & +13\% \\
torque limit, knee (N\,m) & 45.0 & 34.9 & 45.4 & -23\% \\
foot friction & 0.80 & 0.63 & 1.00 & -37\% \\
\bottomrule
\end{tabular}

\end{table}

Because every constant corresponds to a physical property, we can inspect the fitted values against the hidden MuJoCo XML parameters post hoc (Table~\ref{tab:theta}). Most geometric and inertial parameters recover close to ground truth, including total mass (\thMassFit{}~kg vs. \thMassTrue{}~kg) and limb lengths within a few millimeters. Target recordings also directly correct poor initial estimates: for passive joint damping, the LLM initialized at \thDampFirst{}, and Levenberg--Marquardt moved it to \thDampFit{} against the true \thDampTrue{}.

Remaining discrepancies reflect clear identifiability and modeling trade-offs. Motor damping differs by \thKdErr{} because motor damping and passive joint damping both act on joint velocity, making only their sum identifiable from trotting data. Knee torque limits remain off by \thKneeErr{} because the knees seldom saturate during a trot, and ground friction (\thMuErr{}) trades off against the simplified rolling-foot geometry. From a grey-box identification standpoint, fitted constants in a reduced-order model act as effective parameters that absorb unmodeled effects~\cite{ljung1999} (such as leg rotational inertia and contact compliance), so exact recovery of every CAD parameter is neither expected nor required as long as the lumped dynamics match over the task's operating regime.

Some initial guesses also match the simulator exactly, such as motor stiffness (\thKpFirst{} vs. \thKpTrue{}) and nominal torque limits. These values reflect published Unitree Go2 specifications or prior knowledge in the LLM, so evaluating on physical hardware remains necessary to separate datasheet priors from simulator familiarity.

The diagnostic reports show how the LLM uses residuals to guide structural edits. After cycle~5 on walking Rep.~1, its report flagged stance-foot slip alongside roll and pitch residuals; in cycle~6 it introduced rolling-ball foot kinematics to address slip. As shown in Figure~\ref{fig:report}, the post-fit report verified that stance-foot slip vanished, noted explicitly that roll and pitch residuals persisted, and listed untested hypotheses (joint-limit contacts, per-link rotational inertias, and velocity-dependent contact impedance) for future cycles.

\begin{figure}[htb]
\centering
\fbox{\begin{minipage}{0.97\linewidth}
\begin{Verbatim}
The open structural errors after v5 were roll (0.38 rad/s RMS per 0.1 s, fitted data), a pitch-up bias
(+0.6 deg) and stance feet that slip more in the model than in MuJoCo (-0.08 vs -0.03 m/s).

Rolling feet brought the stance-foot velocity in line with MuJoCo (the slip difference is gone). Roll
and pitch did not improve: neither residual is explained by the forms tried in v5-v6 (abduction gains,
lateral geometry, Ixz, foot rolling). Candidates for a later run: joint-limit contacts (MuJoCo's joint
ranges), per-link rotational inertia of the legs (the point masses have none), or MuJoCo's soft-contact
model (solref / impedance), which acts as a velocity-dependent stiffness.
\end{Verbatim}
\end{minipage}}
\caption{Verbatim excerpts from the LLM's diagnostic report on walking (Rep.~1) before (top) and after (bottom) adding rolling-ball feet in cycle~6.}
\label{fig:report}
\end{figure}

\subsection{Simulation Throughput}
\label{sec:speed}

\begin{table}[htb]
\centering
\caption{Forward simulation throughput (steps per second on one RTX~3070) for rollouts from recorded states and commands, evaluated at the fastest batch size up to 16,384.}
\label{tab:speed}
\small
\begin{tabular}{lllll}
\toprule
Task & Our model: steps/s & Simulator & Simulator: steps/s & Speed-up \\
\midrule
Walking & 471,652 & MJX (GPU) & 21,470 & 22x \\
Handstand & 134,626 & MJX (GPU) & 21,491 & 6x \\
Half-turn jump$^*$ & 268,877 & MJX (GPU) & 21,490 & 13x \\
Pick and lift & 934,342 & MuJoCo (CPU, threaded) & 13,345 & 70x \\
Centering under shoves & 1,704,744 & MuJoCo (CPU, threaded) & 25,317 & 67x \\
Stacking & 5,534,844 & MuJoCo (CPU, threaded) & 17,263 & 321x \\
\bottomrule
\end{tabular}

\end{table}

Because the synthesized models omit detailed collision meshes and unnecessary degrees of freedom, they execute quickly on a single consumer GPU (Table~\ref{tab:speed}). Forward rollouts achieve \speedGoMin{}--\speedGoMax{} times higher throughput than MJX on the quadruped tasks and \speedPandaMin{}--\speedPandaMax{} times higher throughput than multi-threaded CPU MuJoCo on the arm tasks (where Panda finger meshes exceed MJX memory limits). This throughput allows each cycle's PPO policy to train in minutes on one RTX~3070.

\subsection{Computational and Token Cost}
\label{sec:cost}

\begin{table}[htb]
\centering
\caption{Median computational and token cost per six-cycle run across three repetitions on one RTX~3070 desktop. Fit: parameter identification; Training: policy optimization; Running: target episodes, diagnostics, and online MPPI planning; LLM: generation time; LLM out: output tokens including reasoning; Cache: prompt-cached input tokens.}
\label{tab:llm}
\small
\setlength{\tabcolsep}{4pt}
\begin{tabular}{lllllll}
\toprule
Task & Fit (h) & Training (h) & Running (h) & LLM (h) & LLM out (k tok.) & Cache (M tok.) \\
\midrule
Walking & 1.3 & 1.6 & 0.2 & 0.7 & 195 & 36 \\
Handstand & 0.8 & 1.5 & 0.1 & 0.6 & 189 & 35 \\
Half-turn jump$^*$ & 1.5 & 1.6 & 0.3 & 0.3 & 147 & 43 \\
Pick and lift & 0.9 & 0.0 & 1.5 & 0.9 & 214 & 49 \\
Centering under shoves & 0.8 & 1.5 & 0.3 & 0.7 & 191 & 36 \\
Stacking & 0.9 & 0.0 & 5.2 & 0.8 & 245 & 65 \\
\bottomrule
\end{tabular}

\end{table}

A full six-cycle run requires \machHMin{}--\machHMax{} hours of compute on a single desktop plus \llmHMin{}--\llmHMax{} hours of LLM generation time (Table~\ref{tab:llm}). On PPO tasks, compute divides roughly evenly between parameter fitting and policy training; on planner tasks, most wall-clock time goes to running online MPPI during target execution. Each run consumes \llmOutMin{}--\llmOutMax{} thousand output tokens (including reasoning) alongside tens of millions of prompt-cached input tokens, which we report in raw token counts rather than currency as API pricing evolves. These compute and token costs are paid once per task, while physical interaction remains bounded to a few thousand to a few tens of thousands of steps.

\section{Discussion and Limitations}
In simulation, the evidence supports our central claim: an LLM can author compact physical models whose fitted parameters enable standard controllers to approach true-physics performance from orders of magnitude fewer target steps than model-free RL, whereas a neural-network ensemble on identical data fails. The mechanism is straightforward. Low-dimensional physical equations extrapolate beyond the collected trajectories, while closed-loop controllers inevitably push the robot into states outside the training distribution.

\paragraph{Simulation evaluation and prior knowledge.}
All target executions in this study occur in MuJoCo rather than on physical hardware. Although the LLM never accessed the target XML files, it may hold prior knowledge about MuJoCo conventions or published Unitree Go2 and Franka Panda parameters from pretraining, as seen in several exact initial actuator guesses in Table~\ref{tab:theta}. While the quadruped runs already apply noisy onboard encoder, IMU, and state-estimator models and withhold global horizontal position, simulation still omits real-world effects such as communication latency, actuator heating, gearbox backlash, and vision noise on manipulation object poses. Validating the loop on physical robots is the primary next step.

\paragraph{Experimental scope and baselines.}
Our learned-dynamics comparison evaluates a standard MBPO-style neural ensemble inside our identification and control pipeline, with one repetition per task versus three for our method. We did not benchmark end-to-end model-based RL methods such as DreamerV3~\cite{hafner2023dreamerv3} or TD-MPC2~\cite{hansen2024tdmpc2}, which learn a task-specific latent dynamics model jointly with the policy rather than a reusable model of the robot, under the same strict step budget. Human engineering also remains present in the frozen task setups: rewards for three tasks were chosen from earlier development runs, the MPPI planners and stacking layout were manually refined, and the hidden evaluation contracts were authored from video measurements (Section~\ref{sec:setup}). While sharing these components ensures a fair comparison across dynamics models, automating controller and reward design alongside modeling remains open.

\paragraph{Model selection and evaluation variance.}
Each run submits the cycle that performed best on its own target recordings, which does not always coincide with the peak cycle on the hidden evaluation (Appendix Table~\ref{tab:cycles}). On the two longest contact-rich tasks (30~s centering and 50~s stacking), minor numerical drift on the GPU can shift re-evaluated scores of the exact same controller by a few hundredths.

\section{Conclusion}
An LLM can write continuous physical models of robots and manipulated objects accurately enough that standard RL policies and sampling planners approach their true-physics performance from one demonstration video and thousands of times fewer target steps than model-free learning. The analytical structure of the equations is essential: on identical recordings, a neural-network dynamics model fits the training trajectories more closely yet fails in closed-loop control due to poor out-of-distribution generalization. Extending this pipeline from simulated targets to real robot hardware is the immediate next step.

{\small
\bibliographystyle{plain}
\bibliography{references}
}

\clearpage
\appendix
\section{Per-Cycle Scores and Prediction Error}

\begin{table}[htb]
\centering
\caption{Evaluation score and cumulative target steps (in parentheses) after each cycle. Asterisks mark the cycle submitted by each run based on its own recordings. Cycle~1 uses no target data from the current task (initial LLM constants, or transferred walking and handstand models for the jump). Neural-network results are for Rep.~1.}
\label{tab:cycles}
\renewcommand{\arraystretch}{0.92}
\resizebox{\linewidth}{!}{
\begin{tabular}{llllllllll}
\toprule
Task & Rep. & Cycle 1 & Cycle 2 & Cycle 3 & Cycle 4 & Cycle 5 & Cycle 6 & NN & Ceiling \\
\midrule
Walking & 1 & 0.07 (0) & 0.52 (289) & 0.58 (1.3 k) & 0.76 (2.3 k) & 0.81 (3.1 k) & 0.82* (4.1 k) & 0.00 & 0.93 \\
 & 2 & 0.51 (0) & 0.56 (1.0 k) & 0.67 (2.0 k) & 0.80 (3.0 k) & 0.82 (4.0 k) & 0.82* (5.0 k) &  &  \\
 & 3 & 0.69 (0) & 0.71 (1.0 k) & 0.69 (2.0 k) & 0.72 (3.0 k) & 0.72 (4.0 k) & 0.74* (5.0 k) &  &  \\
Handstand & 1 & 0.00 (0) & 0.00 (1.2 k) & 0.44 (2.5 k) & 0.06 (3.5 k) & 0.17 (4.2 k) & 1.00* (4.8 k) & 0.00 & 1.00 \\
 & 2 & 0.00 (0) & 0.00 (1.2 k) & 0.00 (1.4 k) & 0.94 (1.7 k) & 1.00* (3.0 k) & 1.00 (4.0 k) &  &  \\
 & 3 & 0.00 (0) & 0.00 (1.2 k) & 0.00* (2.2 k) & 0.00 (3.4 k) & 0.00 (4.7 k) & 0.00 (5.9 k) &  &  \\
Half-turn jump$^*$ & 1 & 0.00 (0) & 0.02 (750) & 0.22 (1.5 k) & 0.00 (2.2 k) & 0.89* (3.0 k) & 0.75 (3.8 k) & 0.00 & 0.94 \\
 & 2 & 0.00 (0) & 0.20 (1.0 k) & 0.21 (1.7 k) & 0.42 (2.5 k) & 0.84 (3.5 k) & 0.84* (4.5 k) &  &  \\
 & 3 & 0.87* (0) & 0.90 (1.0 k) & 0.90 (2.0 k) & 0.90 (3.0 k) & 0.90 (4.0 k) & 0.90 (5.0 k) &  &  \\
Pick and lift & 1 & 0.00 (0) & 1.00 (1.5 k) & 1.00 (3.0 k) & 0.98 (4.5 k) & 1.00 (6.0 k) & 0.94* (7.5 k) & 0.00 & 1.00 \\
 & 2 & 0.00 (0) & 0.51 (1.5 k) & 1.00 (3.0 k) & 0.99 (4.5 k) & 1.00* (6.0 k) & 1.00 (7.5 k) &  &  \\
 & 3 & 0.67 (0) & 0.97 (1.5 k) & 0.96 (3.0 k) & 1.00 (4.5 k) & 1.00 (6.0 k) & 1.00* (7.5 k) &  &  \\
Centering under shoves & 1 & 0.04 (0) & 0.11 (6.9 k) & 0.04 (14.4 k) & 0.47 (21.9 k) & 0.62 (29.4 k) & 0.82* (36.9 k) & 0.02 & 0.86 \\
 & 2 & 0.00 (0) & 0.25 (6.9 k) & 0.54 (14.4 k) & 0.49* (21.9 k) & 0.49 (29.4 k) & 0.34 (36.9 k) &  &  \\
 & 3 & 0.02 (0) & 0.02 (7.5 k) & 0.02 (15.0 k) & 0.42 (22.2 k) & 0.59 (29.7 k) & 0.80* (37.2 k) &  &  \\
Stacking & 1 & 0.00 (0) & 0.94* (12.5 k) & 0.89 (25.0 k) & 0.99 (37.5 k) & 1.00 (50.0 k) & 0.88 (62.5 k) & 0.00 & 1.00 \\
 & 2 & 0.73 (0) & 0.74 (12.5 k) & 0.99 (25.0 k) & 1.00* (37.5 k) & 0.75 (50.0 k) & 0.50 (62.5 k) &  &  \\
 & 3 & 0.00 (0) & 1.00 (12.5 k) & 0.95 (25.0 k) & 1.00 (37.5 k) & 0.97* (50.0 k) & 0.99 (62.5 k) &  &  \\
\bottomrule
\end{tabular}
}
\end{table}

\begin{figure}[!htb]
\centering
\includegraphics[width=0.86\linewidth]{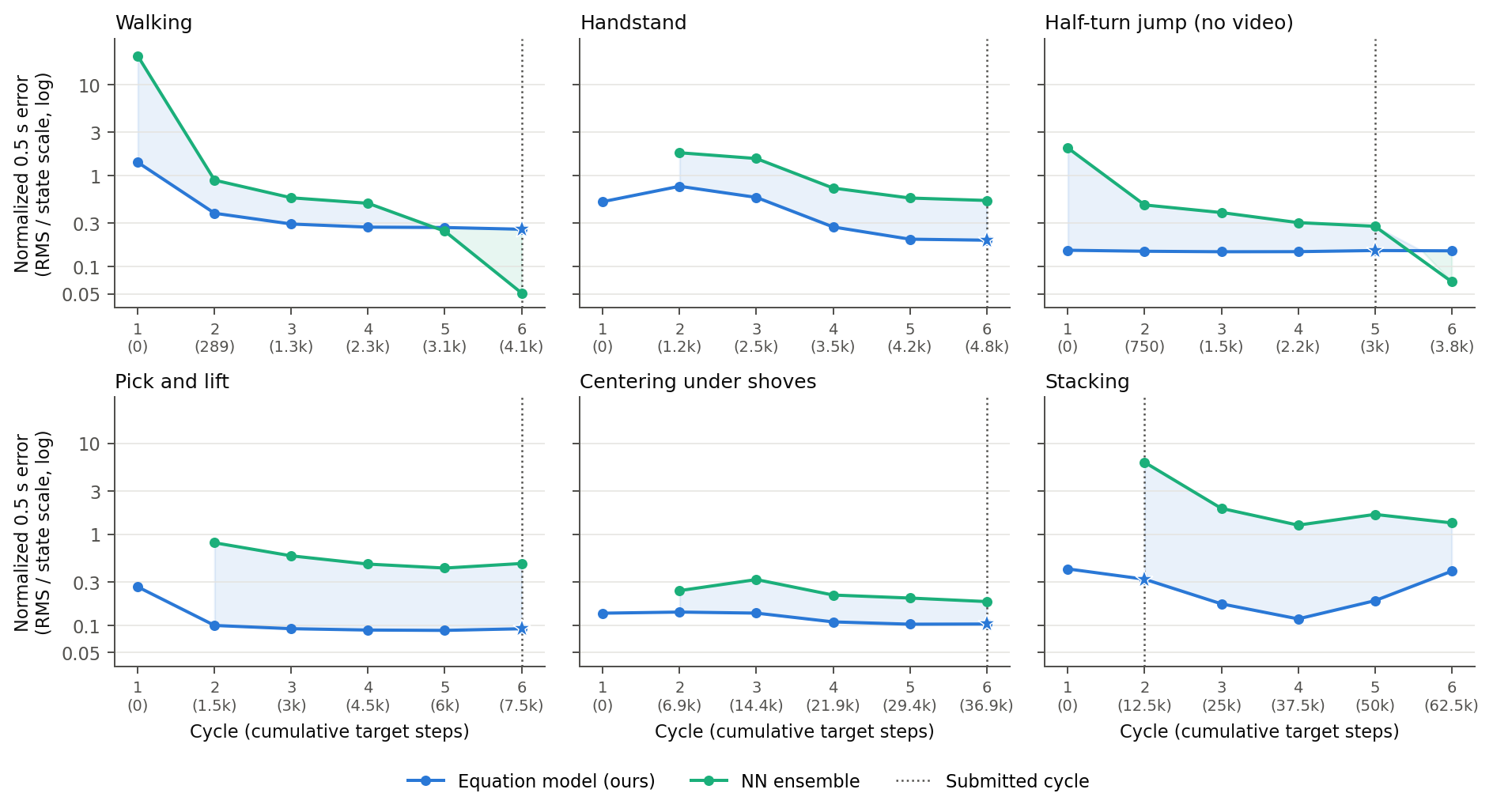}
\caption{Normalized 0.5~s open-loop prediction error (state RMS divided by characteristic state scale, shared log y-axis) on our controller's unseen evaluation episodes across cycles~1--6 (Rep.~1), with cumulative target steps shown beneath each cycle. Dotted vertical lines and stars mark each run's submitted cycle (matching asterisks in Table~\ref{tab:cycles}). At cycle~1, the neural-network model exists only on walking (fitted to video pseudo-states) and half-turn jump (fitted to inherited walking and handstand recordings).}
\label{fig:errdata}
\end{figure}

Table~\ref{tab:cycles} lists evaluation scores and cumulative target steps for every cycle across all repetitions, and Figure~\ref{fig:errdata} tracks the open-loop evaluation prediction error of both dynamics models as target data grows.

\clearpage
\section{Implementation and Baseline Details}
\label{app:details}

\paragraph{System identification and variant selection.}
Models integrate continuous-time dynamics at $\Delta t = 0.02$~s (50~Hz) via fixed-step semi-implicit Euler substeps. Target-round identification runs damped Levenberg--Marquardt in two multiple-shooting stages ($H = 10$ then $H = 25$ steps; 0.2~s and 0.5~s) using forward-mode Jacobians batched in 256-segment blocks, a soft prior $\Sigma_0 = 0.3\,I$ in normalized coordinates $z(\phi) = \sigma(\phi)$, and a 5-minute cap per variant fit (10-minute total variant-stage deadline: 60\% for held-out selection, 40\% for refitting ensemble members on all data). Each variant warm-starts from its prior cycle's fit. Stability filtering runs 64 rollouts of 50 steps from perturbed, fallen, fast, and deep-contact states under random commands, requiring $\ge 95\%$ finite trajectories. Surviving variants are ranked by mean normalized open-loop error at 10- and 25-step horizons on every second episode of the newest cycle; stable variants within $1.5\times$ of the winner's error (up to three members) form the ensemble.

\paragraph{Quadruped hardware sensor model.}
On walking, handstand, and half-turn jump, target recordings pass through an onboard sensor view before identification, variant selection, or diagnostics (no motion capture). Measured channels add zero-mean per-frame Gaussian white noise: joint angles ($0.002$~rad), joint rates ($0.05$~rad/s), IMU pitch and roll ($0.005$~rad), yaw ($0.01$~rad), and body angular rates ($0.02$~rad/s). Kinematic-IMU estimator channels add per-frame white noise and per-clip constant bias: trunk height ($\sigma_{\text{white}} = 0.01$~m, $\sigma_{\text{bias}} = 0.01$~m) and linear velocity ($\sigma_{\text{white}} = 0.05$~m/s, $\sigma_{\text{bias}} = 0.05$~m/s). Unobserved world coordinates $(x, y)$ are masked with zero loss weight.

\paragraph{Controllers.}
PPO uses a $[256, 256]$ policy MLP and $[256, 256]$ value MLP, $\gamma = 0.99$, GAE~\cite{schulman2016gae} $\lambda = 0.95$, clip $0.2$, 4 epochs over 4 minibatches, $\text{lr} = 3\times 10^{-4}$, and log-normal parameter randomization around fitted constants ($\sigma_\theta = 0.15$ for handstand and jump, $0.20$ for walking, $0.30$ for centering). Each 15-minute cycle spends two-thirds training from the incumbent policy and one-third on a fresh-start candidate across all ensemble members. Staged MPPI (pick-and-lift and stacking) follows a frozen stage machine, sampling $K = 96$ end-effector paths (position and yaw, knot std $[0.015, 0.015, 0.015]$~m and $0.05$~rad, knot spacing 4) over $H = 12$ steps (0.24~s), mapping via fixed IK to joint commands, rolling out in the primary fitted model, and weighting costs by softmax temperature $\lambda = 0.1$ scaled to the batch interquartile spread.

\paragraph{Neural-network dynamics baseline.}
The baseline uses an ensemble of $M = 3$ MLPs (three 256-unit SiLU~\cite{elfwing2018silu} hidden layers, linear output) trained from independent seeds and bootstrapped windows on the exact sensor-view clips available at the LLM arm's submitted cycle (Rep.~1). Inputs concatenate standardized measured states (excluding translation-invariant/unmeasured $(x, y)$) and commands scaled to $[-1, 1]$. Each member predicts a bounded state increment,
\begin{equation*}
  x_{t+1} = x_t + \sigma_{\Delta}\, C \tanh\!\left(\frac{\text{MLP}(z_t)}{C}\right), \qquad C = 5,
\end{equation*}
with per-state empirical step standard deviation $\sigma_{\Delta}$; unmeasured $(x, y)$ integrate via $p_{t+1} = p_t + \Delta t\, v_{t+1}$. Adam~\cite{kingma2015adam} ($\text{lr} = 10^{-3}$, weight decay $10^{-4}$, batch 256, grad clip 5.0) minimizes state-scaled residuals matching the LLM arm's scaling and sensor weights: 2,000 one-step iterations followed by 10-step (0.2~s) rollout loss, with held-out checkpoint selection and early stopping (patience 25 evaluations every 200 steps) within the matched 5-minute budget, warm-started across cycles. PPO trains across all three members; MPPI queries the ensemble mean.

\end{document}